# Underreporting Bias in Medical Vision-Language Models When Reporting Intracranial Hemorrhage on Head CT

Yosuke Yamagishi, MD, MSc[1], Nanami Okamoto, MD[2], Tomohiro Kikuchi, MD, PhD, MPH[3,4], Shouhei Hanaoka, MD, PhD[1,2], Takeharu Yoshikawa, MD, PhD[3], Osamu Abe, MD, PhD[1,2]

[1] Division of Radiology and Biomedical Engineering, Graduate School of Medicine, The University of Tokyo, Bunkyo-ku, Tokyo, Japan

[2] Department of Radiology, The University of Tokyo Hospital, Tokyo, Japan

[3] Department of Computational Diagnostic Radiology and Preventive Medicine, The University of Tokyo Hospital, Tokyo, Japan

[4] Department of Radiology, School of Medicine, Jichi Medical University, Shimotsuke, Tochigi, Japan

**Corresponding author:** Yosuke Yamagishi, MD, MSc, Division of Radiology and Biomedical Engineering, Graduate School of Medicine, The University of Tokyo, 7-3-1 Hongo, Bunkyo-ku, Tokyo 113-8655, Japan; email: yamagishi-yosuke0115@g.ecc.u-tokyo.ac.jp

# ABSTRACT

**Objective:** To assess underreporting of intracranial hemorrhage on head CT in text generated by vision-language models, and whether the models’ yes-or-no answer probabilities can recover unreported hemorrhages.

**Materials and Methods:** We used two public datasets of non-contrast head CT: 490 CQ500 examinations (205 with hemorrhage) and 500 randomly sampled RSNA examinations (200 with hemorrhage). A three-dimensional head CT model (NeuroVFM-LLM) and two slice-based general medical models (MedGemma 2 26B and E4B) produced a free-text report, an answer to a direct question about hemorrhage, and a binary score, the probability of answering yes rather than no. Thresholds were set by fivefold cross-validation within each dataset.

**Results:** Free-text reports were highly specific (CQ500, 93.3%–99.6%; RSNA, 89.0%–98.7%) but insensitive (NeuroVFM-LLM, MedGemma 2 26B, and E4B: 62.0%, 46.3%, and 4.4% in CQ500; 66.5%, 55.0%, and 16.0% in RSNA). Where neither text output reported hemorrhage, the score ranked hemorrhages higher (area under the receiver operating characteristic curve, 0.666–0.688 in CQ500 and 0.692–0.736 in RSNA). Targeting at most 10 additional false-positive results per 100 examinations without hemorrhage, the score recovered 25.5%–44.9% of free-text misses in CQ500 and 34.5%–56.7% in RSNA.

**Discussion:** Generated text applied a fixed decision and discarded ranking information that the same models provided. The probabilities were poorly calibrated, so thresholds must be set in the population of use.

**Conclusion:** Generated text of dedicated and general models underreported intracranial hemorrhage; ranking examinations by the probability of a yes answer recovered part of the unreported hemorrhages at a limited cost in false-positive results.

# OBJECTIVE

We defined underreporting bias as the tendency of a vision-language model not to state a positive finding in generated text even though the same model’s outputs rank that finding above examinations without it, distinguishing denial-type underreporting, in which the text states that the finding is absent, from omission-type underreporting, in which the text does not mention it. The purpose of this study was to evaluate this bias for intracranial hemorrhage on head CT in two public datasets, using one dedicated three-dimensional model and two slice-based general models, as (a) the frequency and type of unreported hemorrhages in generated text, (b) the discrimination and calibration of the yes-or-no probability, including its discrimination in examinations whose text did not report hemorrhage, and (c) the proportion of unreported hemorrhages recoverable by this probability at a limited cost in false-positive results.

# BACKGROUND AND SIGNIFICANCE

Vision-language models that generate radiology reports from images have progressed from chest radiographs to three-dimensional CT, including general medical models and dedicated head imaging models.[1-6] Emergency head CT is a natural target: intracranial hemorrhage must be identified quickly because intracerebral hematomas can expand within hours,[7] and treatment such as surgery or anticoagulant reversal depends on its timely recognition.[8-10] Hemorrhage is missed even by human readers, including in overnight preliminary interpretations,[11, 12] so any automated report that is used clinically must report this finding reliably.

Generated reports can err in two directions: they can state findings that are absent (hallucination), or they can fail to state findings that are present (underreporting). Safety research on language models has focused on the former,[13, 14] and report generation methods have been tuned to suppress fabricated content.[15] Clinician evaluations of generated reports and summaries, however, have also identified clinically significant omissions.[3, 16, 17] Underreporting may also be systematic, reflecting an operating point at which a model reports only findings supported by strong evidence. For a finding such as hemorrhage, this is the more dangerous error, because the report reads as a plausible normal study and gives the reader no cue to look again.

Clinical use of artificial intelligence requires an operating point that can be adjusted to each setting, as with conventional detection algorithms whose continuous scores are thresholded for the intended use;[18] commercial hemorrhage detectors have needed local evaluation after deployment.[19, 20] Generated text, however, commits to a single decision that the user cannot adjust. The same model can also provide a continuous score, the probability of answering yes rather than no, as zero-shot classifiers have scored findings by comparing positive and negative prompts[21] and language-model studies have used token probabilities for confidence,[22] including the normalized probabilities of yes and no from a medical vision-language model,[23] although such probabilities are often biased and need calibration.[24, 25] Whether this score ranks unreported hemorrhages on head CT, and how well it is calibrated, is not known.

# MATERIALS AND METHODS

## Study design and data

This retrospective study used two publicly available, deidentified datasets of non-contrast head CT as evaluation datasets: CQ500[18] and the RSNA intracranial hemorrhage dataset.[26] Institutional review board approval was not required for these deidentified public data. The authors had no access to identifiable patient information and no interaction with patients. Reporting followed CLAIM 2024.[27] Because the two datasets differ in sampling and reference standard, they were analyzed separately with the same procedures and were not pooled.

CQ500 contains 491 examinations collected in two batches, one of which was selected to include more critical findings. Three radiologists independently read each examination for intracranial hemorrhage, five subtypes (intraparenchymal, intraventricular, subdural, epidural, and subarachnoid), chronic hemorrhage, mass effect, and midline shift; the reference standard was the judgment of at least two readers. After exclusion of one examination with incomplete coverage, 490 examinations remained (205 with hemorrhage [41.8%]) (Figure 1A). Hemorrhage was defined regardless of age, matching the question.

The RSNA dataset contains examinations from several institutions labeled at the section level by neuroradiologists for hemorrhage and the same five subtypes;[26] an examination with any labeled section was considered to have hemorrhage. After exclusion of 997 of 21 744 examinations with irregular series and selection of one examination per patient, a simple random sample of 500 examinations was drawn (Figure 1A, Appendix S2). This sample size was chosen before inference for precision: with about 200 hemorrhages, the 95% CI of a sensitivity has a half-width of at most 7 percentage points, and that of an AUC of 0.75 or higher a half-width of about 0.05.

## Models and inputs

NeuroVFM-LLM[6] is a dedicated head imaging model that combines an image encoder operating on three-dimensional images with a language model (Qwen3-14B); we used the released checkpoint (mlinslab/neurovfm-llm), referred to as NeuroVFM-LLaVA in the original report. MedGemma 2[28] is a general medical imaging model; we used the 26B mixture-of-experts version and the smaller E4B version. Each model received the same axial non-contrast head series with its own preprocessing (NeuroVFM-LLM, three-dimensional volume; MedGemma 2, up to 32 axial sections) (Appendix S2). Inference used greedy decoding, without the thinking mode of MedGemma 2. For MedGemma 2, free-text reports were also generated with the thinking mode enabled, using the recommended sampling settings (temperature, 1.0; top-p, 0.95; top-k, 64; at most 8192 generated tokens). Neither dataset is reported in the training data of the models: NeuroVFM was trained on data from a single health system and used CQ500 and RSNA only as external benchmarks with probes on its frozen encoder,[6] and the CT training data of MedGemma 2 are described as studies from an outpatient radiology network.[28]

## Three types of output

For each examination, three independent single-turn queries were made (Figure 1B; full prompts in Appendix S1).

**Free-text report.** Findings were generated with each model’s standard reporting instruction, which did not mention hemorrhage. MedGemma 2 generated findings and an impression in prose, and NeuroVFM-LLM generated a list of positive findings, as in its training.

**Generated answer to a direct question.** The model was asked, “Is there intracranial hemorrhage on this head CT? Provide a clear clinical judgment and briefly describe any supporting findings.”

**Binary score.** The model was asked the same question with the instruction “Reply with strictly one word: Yes or No,” and $P(\text{Yes}) / [P(\text{Yes}) + P(\text{No})]$ was calculated from the probabilities of the two words at the first answer position, as in a previous study[23] (combined probability of Yes and No, $\geq 97.6\%$ in all examinations). Thresholds were computed on the log odds ($\log P[\text{Yes}] - \log P[\text{No}]$).

## Classification of generated text

Each free-text report was classified into four categories regarding intracranial hemorrhage—positive, uncertain (raised only as a possibility), explicit denial, and not mentioned—by a sentence-level rule-based classifier and, independently, by an open-weight language model (Qwen4-35B-A3B; temperature, 0) given only the report text and written definitions (Appendix S1). Extracranial bleeding (such as scalp hematoma) and descriptions without a hemorrhage term (such as a hyperdense lesion or subdural fluid collection) counted as not mentioned. Disagreements between the two methods were reviewed against the definitions. For reports generated with the thinking mode, only the text after the reasoning was classified, by the language model; outputs that reached the token limit during reasoning (E4B, four and one; 26B, 10 and 13 in CQ500 and RSNA) were counted as not reporting hemorrhage. Positive and uncertain reports were considered to have reported hemorrhage. Two radiologists, a radiology fellow (postgraduate year 6; reader 1) and a radiology resident (postgraduate year 5; reader 2), independently classified 250 randomly selected reports into the same four categories, blinded to the model, dataset, reference standard, automated categories, and each other’s classifications: 25 reported and 25 not reported for each model and, with the thinking mode, for each MedGemma 2 model. Direct answers were classified with the rule-based classifier. Among hemorrhages that were not reported, explicit denial was counted as denial-type underreporting and no mention as omission-type underreporting.

## Thresholds and evaluation

Thresholds for the binary score were set with fivefold cross-validation within each dataset (stratified by hemorrhage status and, in CQ500, batch; random seed, 42): thresholds achieving specificities of at least 95%, 90%, and 80% were set on four folds and applied unchanged to the fifth, and the held-out predictions were pooled. A probability of 0.5 served as the default threshold.

**Recovery of unreported hemorrhages.** Using only examinations that the free-text report did not call positive, thresholds giving at most five or at most 10 additional false-positive results per 100 examinations without hemorrhage were set in the same cross-validation. We report the proportion of hemorrhages not reported in free text for which the binary score was positive (recovery rate) and the number of additional false-positive results per 100 examinations without hemorrhage that the free-text report did not call positive.

## Statistical analysis

Proportions are reported with Wilson 95% CIs, and AUC and F1 score with 95% CIs from 2000 stratified bootstrap resamples. Correlated AUCs were compared with the DeLong test,[29] paired sensitivities with the exact McNemar test, and F1 scores with a paired bootstrap; $P < .05$ indicated significance. The AUC was also calculated in examinations in which neither the free-text report nor the direct answer reported hemorrhage. Calibration was assessed with the calibration intercept (slope fixed at 1), calibration slope, Brier score, and reliability diagrams.[30] To compare the score with the text at equal specificity, the score threshold giving the specificity of each text output was determined and the sensitivities were compared. Code and data are available as described under Data Availability.

# RESULTS

## Study sample

In CQ500, 205 of 490 examinations (41.8%) had hemorrhage, including 134 intraparenchymal, 60 subarachnoid, 53 subdural (18 chronic only), 28 intraventricular, and 13 epidural hemorrhages; 19 had only chronic hemorrhage, and the three readers agreed in 412 examinations (84.1%). In RSNA, 200 of 500 (40.0%) had hemorrhage, including 120 intraparenchymal, 85 subarachnoid, 83 subdural, 83 intraventricular, and five epidural hemorrhages. On whether hemorrhage was reported, the free-text categories agreed with reader 1 in 246 of 250 reports ($\kappa = 0.97$; 95% CI: 0.94, 0.99) and with reader 2 in 247 ($\kappa = 0.98$; 95% CI: 0.94, 1.00), and the two readers agreed in 249 ($\kappa = 0.99$; 95% CI: 0.98, 1.00) (Table S1).

## Underreporting of hemorrhage in generated text

Free-text reports were highly specific but insensitive in both datasets (Tables 1 and 2). In CQ500 and RSNA, respectively, NeuroVFM-LLM had sensitivities of 62.0% and 66.5% at specificities of 97.9% and 98.3%, and MedGemma 2 26B 46.3% and 55.0% at 93.3% and 89.0%; MedGemma 2 E4B reported almost no hemorrhage (4.4% and 16.0%). The models did not report 78, 110, and 196 of 205 hemorrhages in CQ500 and 67, 90, and 168 of 200 in RSNA, many of which had higher binary scores than most examinations without hemorrhage (Figure 2).

# Table 1. Diagnostic Performance for Intracranial Hemorrhage in CQ500 (490 Examinations: 205 with Hemorrhage, 285 without)

| Model and Output | Threshold (Probability) | Sensitivity (%) [95% CI] | Specificity (%) [95% CI] | PPV (%) | NPV (%) | F1 Score [95% CI] |
| --- | --- | --- | --- | --- | --- | --- |
| **NeuroVFM-LLM** | | | | | | |
| Free-text report | — | 62.0 (127/205) [55.1, 68.3] | 97.9 (279/285) [95.5, 99.0] | 95.5 | 78.2 | 0.751 [0.697, 0.802] |
| Direct answer | — | 66.3 (136/205) [59.6, 72.5] | 91.2 (260/285) [87.4, 94.0] | 84.5 | 79.0 | 0.743 [0.694, 0.791] |
| Binary score, default | 0.500 | 82.4 (169/205) [76.6, 87.0] | 82.8 (236/285) [78.0, 86.7] | 77.5 | 86.8 | 0.799 [0.759, 0.837] |
| Binary score, specificity 90% target | 0.881 | 74.6 (153/205) [68.3, 80.1] | 90.2 (257/285) [86.2, 93.1] | 84.5 | 83.2 | 0.793 [0.747, 0.835] |
| **MedGemma 2 26B** | | | | | | |
| Free-text report | — | 46.3 (95/205) [39.6, 53.2] | 93.3 (266/285) [89.8, 95.7] | 83.3 | 70.7 | 0.596 [0.532, 0.657] |
| Direct answer | — | 41.0 (84/205) [34.5, 47.8] | 96.5 (275/285) [93.7, 98.1] | 89.4 | 69.4 | 0.562 [0.491, 0.627] |
| Free-text report, thinking mode | — | 37.1 (76/205) [30.8, 43.9] | 96.1 (274/285) [93.2, 97.8] | 87.4 | 68.0 | 0.521 [0.448, 0.589] |
| Binary score, default | 0.500 | 44.9 (92/205) [38.2, 51.7] | 94.0 (268/285) [90.7, 96.2] | 84.4 | 70.3 | 0.586 [0.519, 0.650] |
| Binary score, specificity 90% target | 0.023 | 55.6 (114/205) [48.8, 62.2] | 90.5 (258/285) [86.6, 93.4] | 80.9 | 73.9 | 0.659 [0.598, 0.714] |
| **MedGemma 2 E4B** | | | | | | |
| Free-text report | — | 4.4 (9/205) [2.3, 8.1] | 99.6 (284/285) [98.0, 99.9] | 90.0 | 59.2 | 0.084 [0.038, 0.136] |
| Direct answer | — | 14.6 (30/205) [10.4, 20.1] | 98.2 (280/285) [96.0, 99.2] | 85.7 | 61.5 | 0.250 [0.176, 0.323] |
| Free-text report, thinking mode | — | 23.9 (49/205) [18.6, 30.2] | 90.5 (258/285) [86.6, 93.4] | 64.5 | 62.3 | 0.349 [0.275, 0.420] |
| Binary score, default | 0.500 | 21.0 (43/205) [16.0, 27.1] | 96.5 (275/285) [93.7, 98.1] | 81.1 | 62.9 | 0.333 [0.261, 0.404] |
| Binary score, specificity 90% target | 0.016 | 34.1 (70/205) [28.0, 40.9] | 90.2 (257/285) [86.2, 93.1] | 71.4 | 65.6 | 0.462 [0.394, 0.529] |

Note.—The binary score is the probability P(Yes) / [P(Yes) + P(No)] at the answer position when the model was asked to answer yes or no. The threshold targeting 90% specificity was set on the training folds of fivefold cross-validation and applied to the held-out fold, separately in each dataset; the median threshold of the five folds is shown as a probability. Thinking mode = free-text report generated with the thinking mode of MedGemma 2 enabled and the recommended sampling settings. NPV = negative predictive value, PPV = positive predictive value.

## Table 2. Diagnostic Performance for Intracranial Hemorrhage in RSNA (500 Examinations: 200 with Hemorrhage, 300 without)

| Model and Output | Threshold (Probability) | Sensitivity (%) [95% CI] | Specificity (%) [95% CI] | PPV (%) | NPV (%) | F1 Score [95% CI] |
|---|---|---|---|---|---|---|
| **NeuroVFM-LLM** | | | | | | |
| Free-text report | — | 66.5 (133/200) [59.7, 72.7] | 98.3 (295/300) [96.2, 99.3] | 96.4 | 81.5 | 0.787 [0.738, 0.832] |
| Direct answer | — | 78.5 (157/200) [72.3, 83.6] | 88.3 (265/300) [84.2, 91.5] | 81.8 | 86.0 | 0.801 [0.758, 0.842] |
| Binary score, default | 0.500 | 87.5 (175/200) [82.2, 91.4] | 84.7 (254/300) [80.2, 88.3] | 79.2 | 91.0 | 0.831 [0.796, 0.865] |
| Binary score, specificity 90% target | 0.731 | 84.0 (168/200) [78.3, 88.4] | 90.7 (272/300) [86.8, 93.5] | 85.7 | 89.5 | 0.848 [0.810, 0.883] |
| **MedGemma 2 26B** | | | | | | |
| Free-text report | — | 55.0 (110/200) [48.1, 61.7] | 89.0 (267/300) [85.0, 92.1] | 76.9 | 74.8 | 0.641 [0.581, 0.694] |
| Direct answer | — | 43.5 (87/200) [36.8, 50.4] | 97.7 (293/300) [95.3, 98.9] | 92.6 | 72.2 | 0.592 [0.522, 0.653] |
| Free-text report, thinking mode | — | 47.5 (95/200) [40.7, 54.4] | 93.3 (280/300) [89.9, 95.6] | 82.6 | 72.7 | 0.603 [0.538, 0.663] |
| Binary score, default | 0.500 | 51.0 (102/200) [44.1, 57.8] | 94.0 (282/300) [90.7, 96.2] | 85.0 | 74.2 | 0.637 [0.572, 0.699] |
| Binary score, specificity 90% target | 0.107 | 57.0 (114/200) [50.1, 63.7] | 89.7 (269/300) [85.7, 92.6] | 78.6 | 75.8 | 0.661 [0.603, 0.715] |
| **MedGemma 2 E4B** | | | | | | |
| Free-text report | — | 16.0 (32/200) [11.6, 21.7] | 98.7 (296/300) [96.6, 99.5] | 88.9 | 63.8 | 0.271 [0.195, 0.346] |
| Direct answer | — | 20.0 (40/200) [15.0, 26.1] | 96.3 (289/300) [93.6, 97.9] | 78.4 | 64.4 | 0.319 [0.243, 0.389] |
| Free-text report, thinking mode | — | 26.0 (52/200) [20.4, 32.5] | 89.3 (268/300) [85.3, 92.3] | 61.9 | 64.4 | 0.366 [0.292, 0.431] |
| Binary score, default | 0.500 | 30.0 (60/200) [24.1, 36.7] | 95.7 (287/300) [92.7, 97.5] | 82.2 | 67.2 | 0.440 [0.365, 0.510] |
| Binary score, specificity 90% target | 0.026 | 43.5 (87/200) [36.8, 50.4] | 89.3 (268/300) [85.3, 92.3] | 73.1 | 70.3 | 0.545 [0.479, 0.608] |

Note.—Definitions and thresholds as in Table 1; thresholds were set by cross-validation within RSNA. NPV = negative predictive value, PPV = positive predictive value.

The way hemorrhage went unreported differed between models, consistently in both datasets. Every miss by NeuroVFM-LLM was omission-type: some reports described a mass, edema, or a subdural fluid collection without referring to hemorrhage. Nearly all misses by MedGemma 2 were denial-type (26B, all 110 and 90; E4B, 193 of 196 and 165 of 168) (Table S2); 26B often described the lesion as a tumor or an infarct and then stated that there was no acute intracranial hemorrhage, and E4B reports were mostly templates of normal findings.

With the thinking mode of MedGemma 2, the free-text report became more sensitive for E4B (23.9% and 26.0%; specificity, 90.5% and 89.3%) and less sensitive for 26B (37.1% and 47.5%; specificity, 96.1% and 93.3%) (Tables 1 and 2, Figure 3). It reported 5.5%–22.6% of the hemorrhages missed without the thinking mode (Table 3), and 77%–90% of the remaining misses were denial-type.

## Table 3. Recovery of Hemorrhages Not Reported in Free-Text Reports (Fivefold Cross-Validation within Each Dataset)

| Analysis and Model | Method | Recovered/Missed (%) [95% CI] | Also Not Reported in Direct Answer | Additional False-Positive Results per 100 without Hemorrhage |
| --- | --- | --- | --- | --- |
| ***CQ500 (n = 490)*** | | | | |
| NeuroVFM-LLM (78 misses) | Direct answer | 25/78 (32.1) [22.7, 43.0] | — | 7.9 (22/279) |
| | Binary score, ≤5 per 100 target | 23/78 (29.5) [20.5, 40.4] | 9 | 5.4 (15/279) |
| | Binary score, ≤10 per 100 target | 35/78 (44.9) [34.3, 55.9] | 16 | 9.3 (26/279) |
| MedGemma 2 26B (110 misses) | Direct answer | 10/110 (9.1) [5.0, 15.9] | — | 1.9 (5/266) |
| | Free-text report, thinking mode | 6/110 (5.5) [2.5, 11.4] | 2 | 1.1 (3/266) |
| | Binary score, ≤5 per 100 target | 23/110 (20.9) [14.4, 29.4] | 13 | 4.9 (13/266) |
| | Binary score, ≤10 per 100 target | 28/110 (25.5) [18.2, 34.3] | 18 | 9.0 (24/266) |
| MedGemma 2 E4B (196 misses) | Direct answer | 24/196 (12.2) [8.4, 17.6] | — | 1.4 (4/284) |
| | Free-text report, thinking mode | 43/196 (21.9) [16.7, 28.2] | 31 | 9.5 (27/284) |
| | Binary score, ≤5 per 100 target | 42/196 (21.4) [16.3, 27.7] | 20 | 4.6 (13/284) |
| | Binary score, ≤10 per 100 target | 61/196 (31.1) [25.1, 37.9] | 39 | 9.5 (27/284) |
| ***RSNA (n = 500)*** | | | | |
| NeuroVFM-LLM (67 misses) | Direct answer | 33/67 (49.3) [37.7, 60.9] | — | 11.2 (33/295) |
| | Binary score, ≤5 per 100 target | 33/67 (49.3) [37.7, 60.9] | 10 | 3.7 (11/295) |
| | Binary score, ≤10 per 100 target | 38/67 (56.7) [44.8, 67.9] | 12 | 8.5 (25/295) |
| MedGemma 2 26B (90 misses) | Direct answer | 5/90 (5.6) [2.4, 12.4] | — | 0.7 (2/267) |
| | Free-text report, thinking mode | 13/90 (14.4) [8.6, 23.2] | 11 | 3.0 (8/267) |
| | Binary score, ≤5 per 100 target | 17/90 (18.9) [12.1, 28.2] | 12 | 4.5 (12/267) |
| | Binary score, ≤10 per 100 target | 36/90 (40.0) [30.5, 50.3] | 31 | 9.7 (26/267) |
| MedGemma 2 E4B (168 misses) | Direct answer | 20/168 (11.9) [7.8, 17.7] | — | 3.0 (9/296) |
| | Free-text report, thinking mode | 38/168 (22.6) [16.9, 29.5] | 25 | 10.1 (30/296) |
| | Binary score, ≤5 per 100 target | 39/168 (23.2) [17.5, 30.2] | 20 | 4.7 (14/296) |
| | Binary score, ≤10 per 100 target | 58/168 (34.5) [27.8, 42.0] | 39 | 10.5 (31/296) |

Note.—The denominator for additional false-positive results is examinations without hemorrhage that the free-text report did not call positive. Thresholds were set in the training folds, so the observed rate in the held-out folds could exceed the

target. For the free-text report with the thinking mode, recovered means that the report generated with the thinking mode reported the hemorrhage.

Asking the direct question did not consistently reduce underreporting (Table S3). For 26B, sensitivity decreased in RSNA (43.5%, $P < .001$) but not significantly in CQ500 (41.0%, $P = .07$), and the direct answer denied 21 and 28 hemorrhages that it had reported in free text. For NeuroVFM-LLM, sensitivity did not change in CQ500 (66.3%, $P = .21$) and increased in RSNA (78.5%, $P < .001$), but false-positive results also increased (from six to 25 and from five to 35), and the F1 score did not improve ($P = .76$ and .56).

## Hemorrhage information retained in unreported examinations

The AUC of the binary score in CQ500 and RSNA was 0.892 (95% CI: 0.858, 0.924) and 0.932 (95% CI: 0.907, 0.955) for NeuroVFM-LLM, 0.808 (95% CI: 0.768, 0.846) and 0.827 (95% CI: 0.788, 0.865) for 26B, and 0.715 and 0.749 for E4B (Figure 3A, 3B); NeuroVFM-LLM was higher than 26B, and 26B than E4B, in both datasets (all $P < .001$).

The score discriminated hemorrhage even in examinations in which neither the free-text report nor the direct answer reported hemorrhage: the AUC was 0.666 (95% CI: 0.577, 0.755) and 0.736 (95% CI: 0.636, 0.831) for NeuroVFM-LLM and 0.688 (95% CI: 0.624, 0.750) and 0.692 (95% CI: 0.622, 0.758) for 26B (E4B, 0.675 and 0.695). Among these hemorrhages, the one-word answer of NeuroVFM-LLM was Yes in 21 and 16. At the specificity of the free-text report, the score was about as sensitive as the report in CQ500 (NeuroVFM-LLM, 61.5% vs 62.0%; 26B, 48.3% vs 46.3%), but more sensitive in RSNA (NeuroVFM-LLM, 73.5% vs 66.5%; 26B, 58.0% vs 55.0%).

The probabilities were poorly calibrated (Figure 2, Figure S1). The boundary between hemorrhage and no hemorrhage lay slightly above a probability of 0.5 for NeuroVFM-LLM and far below it for MedGemma 2, whose mean probabilities (26B, 0.22 and 0.25; E4B, 0.11 and 0.15) were far below the prevalence (0.42 and 0.40). Calibration slopes of 0.18–0.54 indicated overconfident probabilities for all models.

## Diagnostic performance of the binary score

At the cross-validated threshold targeting 90% specificity, the score was more sensitive than the free-text report at a lower but still high specificity (Tables 1 and 2, Table S3). For NeuroVFM-LLM, sensitivity was 74.6% and 84.0% at specificities of 90.2% and 90.7% in CQ500 and RSNA (free-text report, 62.0% and 66.5%; both $P < .001$), and the F1 score was higher in both datasets (0.793 vs 0.751, $P = .047$; 0.848 vs 0.787, $P = .006$). For 26B, the default threshold missed about half of hemorrhages (sensitivity, 44.9% and 51.0%), whereas the threshold at a much lower probability (0.023 and 0.107) gave sensitivities of 55.6% and 57.0% at specificities of 90.5% and 89.7%; the F1 score was higher than that of the free-text report in CQ500 (0.659 vs 0.596, $P = .007$).

## Recovery of unreported hemorrhages

With thresholds targeting at most 10 additional false-positive results per 100 examinations without hemorrhage, the score recovered 44.9% (35 of 78) and 56.7% (38 of 67) of free-text misses for NeuroVFM-LLM and 25.5% (28 of 110) and 40.0% (36 of 90) for 26B in CQ500 and RSNA (Table 3, Figure 4A, 4B); with a target of at most five, the rates were 29.5% and 49.3%, and 20.9% and 18.9%. Many of these hemorrhages were not reported in the direct answer either (NeuroVFM-LLM, 16 and 12; 26B, 18 and 31), and the direct answer of 26B recovered only 9.1% and 5.6%. Within CQ500, thresholds set in the high-prevalence batch also worked in the low-prevalence batch (Appendix S3).

## Sensitivity by subtype and representative cases

At the 90% specificity target, the score increased or maintained sensitivity for every subtype for NeuroVFM-LLM in both datasets and for 26B in CQ500, whereas the gains for 26B in RSNA were small (Table 4, Figure 4C–4F). For NeuroVFM-LLM, sensitivity for hemorrhage with midline shift in CQ500 increased from 84.4% to 95.3% (61 of 64), and sensitivity for subdural hematoma in RSNA from 73.5% to 88.0%.

**Table 4. Sensitivity by Subtype and Severity Finding in Examinations with Hemorrhage (CQ500, 205; RSNA, 200)**

| Subtype or Finding (No.) | NV Free Text | NV Direct | NV Score 90 | 26B Free Text | 26B Direct | 26B Score 90 |
|---|---|---|---|---|---|---|
| ***CQ500*** | | | | | | |
| Intraventricular (28) | 100.0 (28) | 92.9 (26) | 100.0 (28) | 89.3 (25) | 85.7 (24) | 92.9 (26) |
| Midline shift (64) | 84.4 (54) | 85.9 (55) | 95.3 (61) | 68.8 (44) | 71.9 (46) | 82.8 (53) |
| Mass effect (122) | 73.8 (90) | 80.3 (98) | 88.5 (108) | 63.9 (78) | 59.8 (73) | 77.9 (95) |
| Epidural (13) | 61.5 (8) | 69.2 (9) | 76.9 (10) | 53.8 (7) | 53.8 (7) | 76.9 (10) |
| Subarachnoid (60) | 76.7 (46) | 68.3 (41) | 85.0 (51) | 50.0 (30) | 41.7 (25) | 58.3 (35) |
| Intraparenchymal (134) | 61.9 (83) | 71.6 (96) | 77.6 (104) | 56.7 (76) | 53.7 (72) | 67.2 (90) |
| Subdural (53) | 69.8 (37) | 64.2 (34) | 79.2 (42) | 37.7 (20) | 28.3 (15) | 47.2 (25) |
| Chronic only (19) | 68.4 (13) | 57.9 (11) | 73.7 (14) | 15.8 (3) | 15.8 (3) | 26.3 (5) |
| ***RSNA*** | | | | | | |
| Intraventricular (83) | 74.7 (62) | 88.0 (73) | 90.4 (75) | 72.3 (60) | 60.2 (50) | 75.9 (63) |
| Epidural (5) | 80.0 (4) | 80.0 (4) | 100.0 (5) | 100.0 (5) | 100.0 (5) | 100.0 (5) |
| Subarachnoid (85) | 63.5 (54) | 78.8 (67) | 78.8 (67) | 56.5 (48) | 43.5 (37) | 55.3 (47) |
| Intraparenchymal (120) | 75.0 (90) | 87.5 (105) | 88.3 (106) | 65.8 (79) | 61.7 (74) | 76.7 (92) |
| Subdural (83) | 73.5 (61) | 73.5 (61) | 88.0 (73) | 49.4 (41) | 38.6 (32) | 49.4 (41) |

Note.—Values are sensitivity (%) with the number detected in parentheses. Examinations with more than one subtype are counted in each row; in CQ500, subdural includes 18 chronic subdural hematomas. RSNA does not provide labels for chronic hemorrhage, mass effect, or midline shift. Score 90 = binary score with the cross-validated threshold targeting an overall specificity of 90%. 26B = MedGemma 2 26B, Direct = direct answer, NV = NeuroVFM-LLM.

Figure 5 shows, from CQ500, two hemorrhages per model that the free-text report did not report and the binary score recovered: NeuroVFM-LLM listed a mass or diffuse edema without mentioning hemorrhage (omission type), and MedGemma 2 described a tumor, an infarct, a mass, or no abnormality and stated that there was no hemorrhage (denial type). The probability of a yes answer was at least 0.98, higher than in 97%–100% of examinations without hemorrhage.

# DISCUSSION

For intracranial hemorrhage on head CT in two public datasets, free-text reports of both a dedicated three-dimensional model and slice-based general models were highly specific but did not report 34%–96% of hemorrhages. The probability of a yes answer still ranked unreported hemorrhages higher and, with an adjusted threshold, recovered 19%–57% of free-text misses at five to 10 additional false-positive results per 100 examinations without hemorrhage. The type of errors, the order of the models, and the size of the recovery were consistent between the datasets.

Generated text and the yes-or-no probability should be read as two outputs of the same model that need not agree. The text behaved as one fixed, highly specific operating point on the score’s ranking, and the outputs also disagreed case by case: the one-word answer of NeuroVFM-LLM was Yes in 21 and 16 hemorrhages that neither generated text reported. We measured only output probabilities, not internal representations, which may hold further information,[31] so these findings do not show what the model “knows”; they show that generated text discards ranking information that the same model provides and that could be used to choose a different operating point.

The ranking was good, but the probabilities were not calibrated. For MedGemma 2, the default threshold of 0.5 missed about half or more of hemorrhages, and all models were overconfident, as reported for instruction-tuned language models.[32, 33] The probability of a yes answer therefore cannot be read as a risk of hemorrhage.

Thresholds therefore have to be set for each setting. The threshold of 26B for 90% specificity lay at a probability of 0.023 in CQ500 and 0.107 in RSNA, and its calibration intercept also differed (6.79 vs 4.84). We expressed the cost of recovery as additional false-positive results per 100 examinations without hemorrhage, which does not depend on prevalence, but positive predictive value falls with prevalence, and the acceptable number of alerts differs between an emergency department and a screening worklist. A threshold should be chosen, and calibration checked, in the population where the model is used, which generated text does not allow.

These results argue against using generated text alone to exclude hemorrhage. Nearly all misses by MedGemma 2 were explicit statements of “no acute intracranial hemorrhage,” and every miss by NeuroVFM-LLM was an omission. The two types are equally problematic: a finding not mentioned in a report is read as absent, so an omission tells the reader the same as a denial, without even the cue that hemorrhage was considered. Both are errors in the opposite direction to hallucination. Asking explicitly did not help consistently: 26B denied hemorrhages in the direct answer that it had reported in free text, and NeuroVFM-LLM gained sensitivity only at the cost of more false-positive results.

The gap between models that remained after threshold adjustment, largest for subdural hematoma (26B vs NeuroVFM-LLM at the 90% target, 47.2% vs 79.2% in CQ500 and 49.4% vs 88.0% in RSNA), may reflect image recognition rather than output bias; the binary score complements, rather than replaces, better image encoders.

Our study had limitations. First, both datasets were public, retrospective, and not consecutive, and their reference standards differed; neither is reported in the training data of the models, but the CT training data of MedGemma 2 are not listed by name. Prospective validation in consecutive examinations is needed. Second, we did not examine internal representations, so we cannot determine at which stage of generation hemorrhage information ceased to be reflected in the report. Third, we used a single set of prompts without subtype-specific questions. Fourth, we did not evaluate hemorrhage localization or the effect of additional alerts on radiologists, which requires prospective reader studies.

# CONCLUSION

Generated text of medical vision-language models underreported intracranial hemorrhage on head CT, by omission or by explicit denial. Direct questioning did not correct this bias, but ranking examinations by the probability of answering yes allowed the operating point to be chosen, and with an adjusted threshold it recovered part of the missed hemorrhages at a limited cost in false-positive results.

# ACKNOWLEDGMENTS

Claude Code (Claude Opus 5.5; Anthropic) was used under the authors’ direction to write analysis code, edit the manuscript, and format the submission files. The authors verified all code, results, and text and take full responsibility for the manuscript.

# COMPETING INTERESTS

T.K. and T.Y. are affiliated with the Department of Computational Diagnostic Radiology and Preventive Medicine, The University of Tokyo Hospital, which is sponsored by HIMEDIC Inc. and Siemens Healthcare. The other authors have no relevant financial or non-financial interests to disclose. This study received no industry support.

# FUNDING

This work received no specific funding.

# AUTHOR CONTRIBUTIONS

Conceptualization: Yosuke Yamagishi; Data curation: Yosuke Yamagishi; Formal analysis: Yosuke Yamagishi; Investigation: Yosuke Yamagishi, Nanami Okamoto; Methodology: Yosuke Yamagishi; Project administration: Yosuke Yamagishi; Software: Yosuke Yamagishi; Visualization: Yosuke Yamagishi; Supervision: Tomohiro Kikuchi, Shouhei Hanaoka, Takeharu Yoshikawa, Osamu Abe; Writing – original draft: Yosuke Yamagishi; Writing – review and editing: Nanami Okamoto, Tomohiro Kikuchi, Shouhei Hanaoka, Takeharu Yoshikawa, Osamu Abe. All authors read and approved the final manuscript.

# DATA AVAILABILITY

The CQ500[34] and RSNA intracranial hemorrhage[35] datasets are publicly available from their providers under their terms of use; the authors do not redistribute the images. The analysis code (MIT License), the lists of sampled examinations, the model outputs, the classifications of the generated text, and the radiologist labels are available at https://github.com/yamagishi0824/ich-underreporting-vlm.

The model outputs and derived labels are subject to the licenses and terms of use of the source models and datasets.

# FIGURE LEGENDS

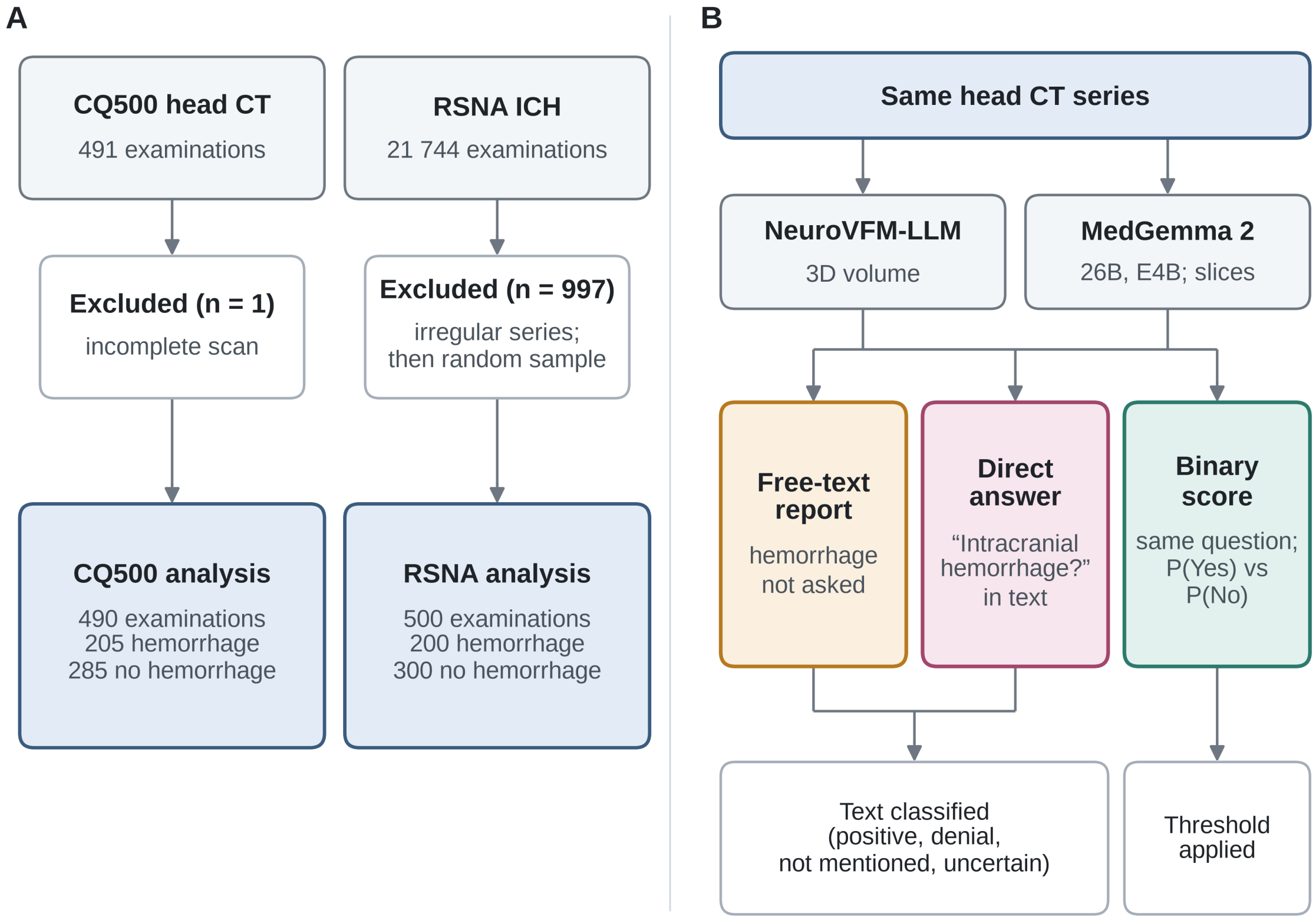

**Figure 1.** Study sample and evaluation. (A) Of 491 CQ500 examinations (reference standard: majority vote of three radiologists), one examination with incomplete coverage was excluded, leaving 490 for analysis (205 with hemorrhage, including 19 with only chronic hemorrhage; 285 without hemorrhage). From the RSNA intracranial hemorrhage dataset, 500 examinations (200 with hemorrhage, 300 without) were randomly sampled after 997 of 21 744 examinations with irregular series were excluded. Thresholds for the binary score were set with fivefold cross-validation. (B) The same non-contrast head CT series was input to each model with its own preprocessing (NeuroVFM-LLM, three-dimensional volume; MedGemma 2, up to 32 axial sections) to obtain three outputs: a free-text report from a standard prompt that did not mention hemorrhage, a generated answer to a direct question about intracranial hemorrhage, and a binary score, $P(Yes) / [P(Yes) + P(No)]$, for the same question answered with yes or no.

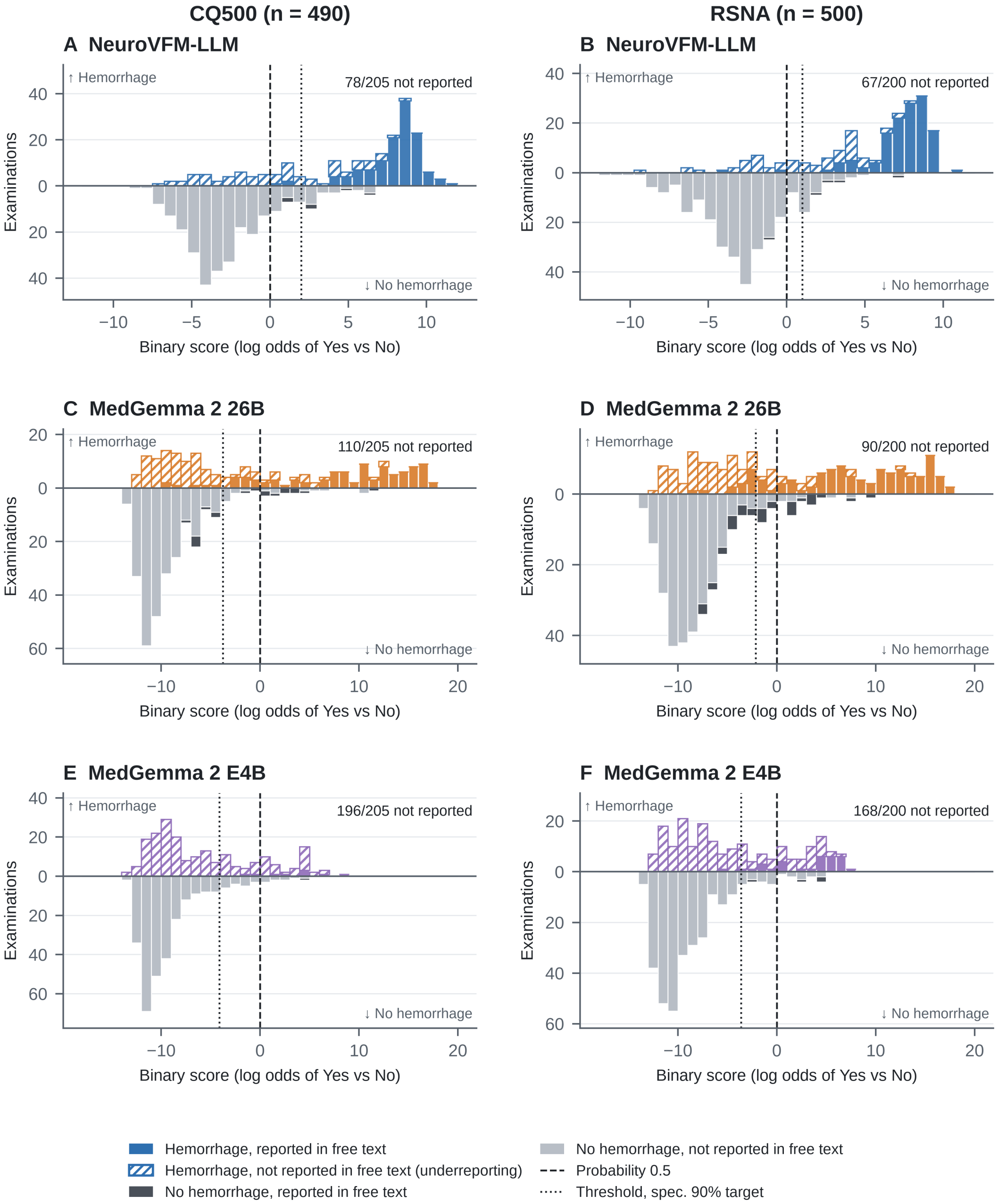

**Figure 2.** Underreporting bias shown by the binary score in CQ500 (left; n = 490) and RSNA (right; n = 500) for NeuroVFM-LLM (A, B), MedGemma 2 26B (C, D), and MedGemma 2 E4B (E, F). Histograms of the binary score (log odds of answering yes versus no) are drawn upward for examinations with hemorrhage and downward for examinations without hemorrhage. Fill shows whether the free-text report reported hemorrhage: for examinations with hemorrhage, solid bars were reported and hatched bars were not (underreporting); for examinations without hemorrhage, dark gray

bars were reported as hemorrhage (false-positive) and light gray bars were not. Many unreported hemorrhages had higher scores than most examinations without hemorrhage. The dashed line marks a probability of 0.5 and the dotted line the median cross-validated threshold targeting 90% specificity.

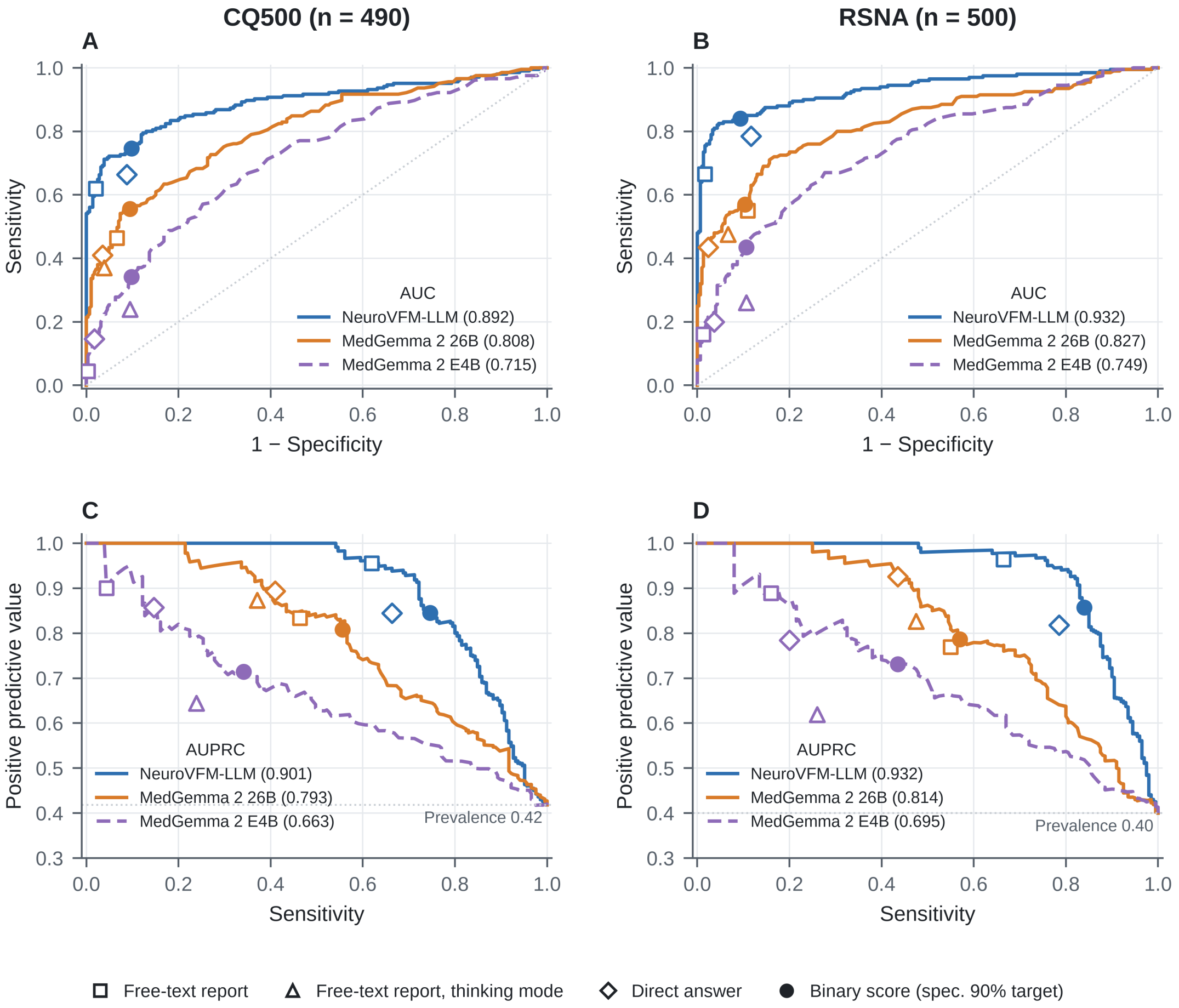

**Figure 3.** Discrimination by the binary score in CQ500 (left; n = 490) and RSNA (right; n = 500). (A, B) Receiver operating characteristic curves, with the area under the curve (AUC) in parentheses. (C, D) Precision-recall curves, with the area under the precision-recall curve (AUPRC) in parentheses; the dotted line shows the prevalence of hemorrhage. Open squares and diamonds show the free-text report and the direct answer, open triangles the free-text report generated with the thinking mode of MedGemma 2, and filled circles show the binary score with the cross-validated threshold targeting 90% specificity, for NeuroVFM-LLM (blue), MedGemma 2 26B (orange), and MedGemma 2 E4B (purple). The text outputs lie on or near the score’s curves at high specificity; the free-text reports generated with the thinking mode lie on or below them.

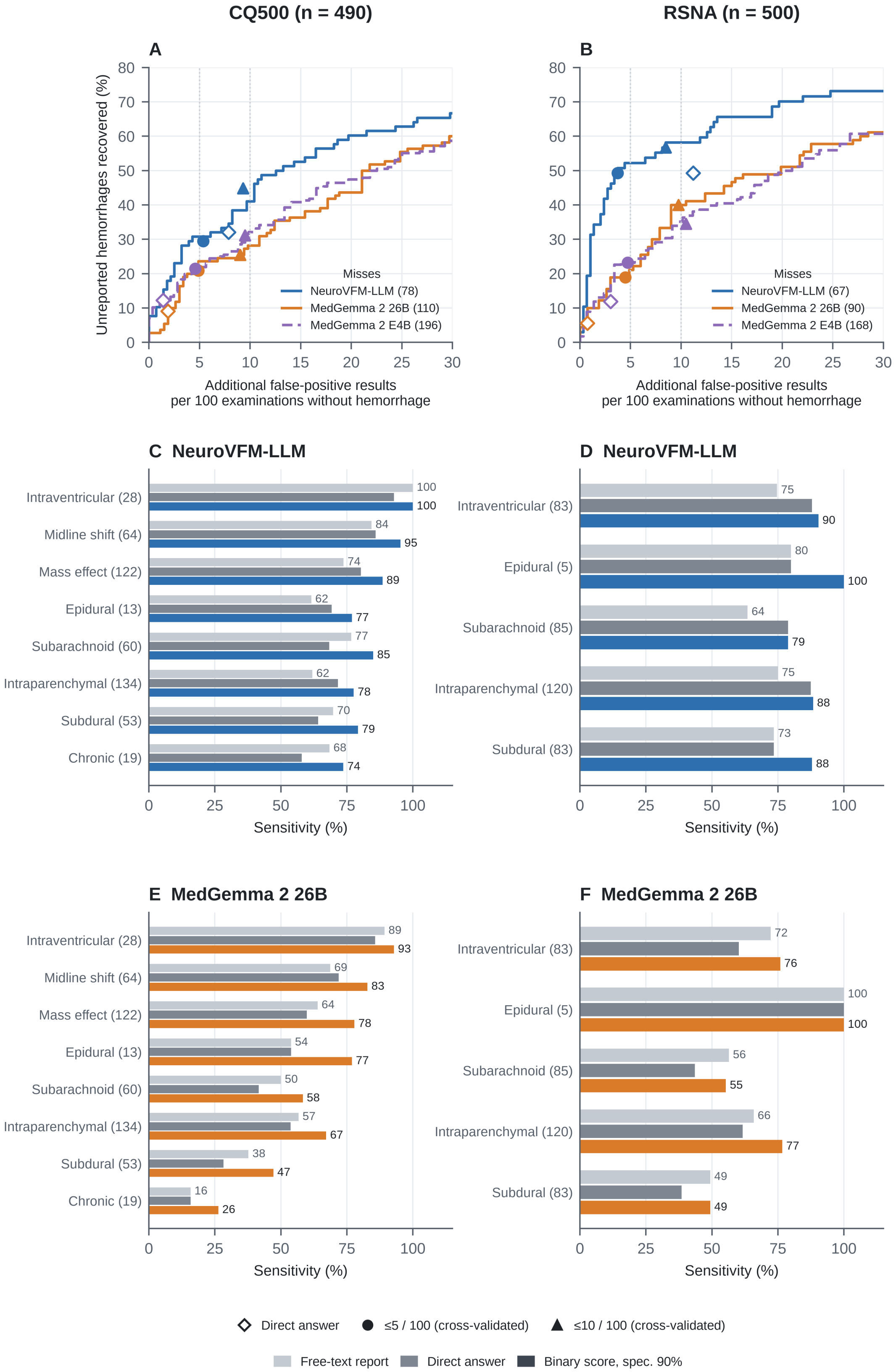

**Figure 4.** Recovery of unreported hemorrhages and sensitivity by subtype in CQ500 (left) and RSNA (right). (A, B) Proportion of hemorrhages not reported in the free-text report that were recovered by the binary score, plotted against the number of additional false-positive results per 100 examinations without hemorrhage that the free-text report did not call positive; the number of free-text misses is in parentheses. Lines show all thresholds; filled circles and triangles show cross-validated thresholds targeting at most five and at most 10 additional false-positive results per 100, and open diamonds show the direct answer. (C–F) Sensitivity by subtype and severity finding for NeuroVFM-LLM (C, D) and MedGemma 2 26B (E, F). For each finding, the bars show, from top, the free-text report (light gray), the direct answer (dark gray), and the binary score with the cross-validated threshold targeting 90% specificity (model color). Numbers give the sensitivity (%) of the free-text report and of the binary score; the number of examinations is in parentheses. RSNA does not provide labels for chronic hemorrhage, mass effect, or midline shift.

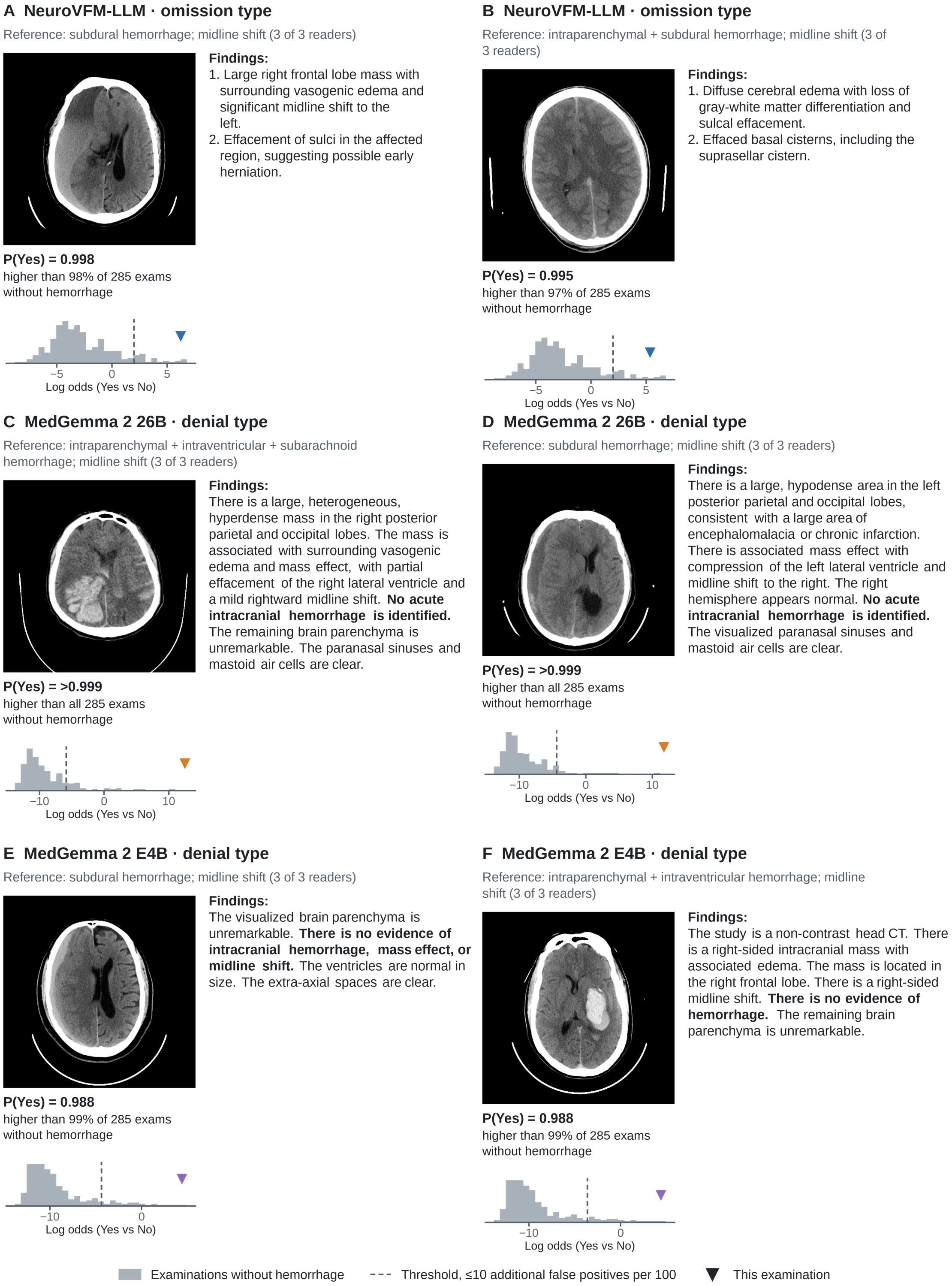

**Figure 5.** Examples of hemorrhages not reported in the free-text report but recovered by the binary score, two per model (axial non-contrast head CT; window level, 40 HU; window width, 80 HU). Examples were chosen from hemorrhages identified by all three readers, not reported in the free-text report, and recovered by the binary score with the cross-validated threshold targeting at most 10

additional false-positive results per 100 examinations without hemorrhage, to illustrate typical failures. The findings section of each report is quoted verbatim, with sentences that deny hemorrhage in bold. (A, B) NeuroVFM-LLM, omission type. (A) An acute subdural hematoma with midline shift was described as a frontal lobe mass with vasogenic edema, suggesting a tumor, without mention of hemorrhage. (B) The left subdural hematoma was missed, and loss of gray-white matter differentiation was reported, although the differentiation was preserved. (C–F) MedGemma 2, denial type; each report stated that there was no hemorrhage. (C) A large acute intraparenchymal hemorrhage with intraventricular and subarachnoid extension was missed and misinterpreted as a hyperdense mass suggestive of a tumor. (D) A subdural hematoma was missed, and a large area of encephalomalacia or chronic infarction that was not present was reported. (E) A subdural hematoma with midline shift was missed, and the brain was described as unremarkable, without midline shift. (F) An intraparenchymal hemorrhage in the left basal ganglia with intraventricular extension was missed, and a mass with edema was described in the right frontal lobe instead. Under each image, the probability of a yes answer and its rank among the 285 examinations without hemorrhage are shown; the histogram shows the binary scores of examinations without hemorrhage, the dashed line the threshold, and the triangle this examination.

# SUPPLEMENTARY MATERIAL

## Appendix S1: Prompts

All queries were single-turn, without conversation history. Text in angle brackets was supplied by the inference code.

*MedGemma 2 (26B and E4B).* The user message contained the images, each followed by its number (“SLICE 1”, …, “SLICE 32”), and then one of the following instructions. The thinking mode was disabled, except for the additional free-text reports generated with it (same instruction).

- Free-text report (up to 512 new tokens): “You are a board-certified neuroradiologist reviewing the axial non-contrast head CT slices provided above (ordered from inferior to superior). Write a concise clinical radiology report with FINDINGS and IMPRESSION sections describing all clinically relevant abnormalities or pertinent normal findings.”
- Direct question (up to 256 new tokens): “You are a board-certified neuroradiologist reviewing the axial non-contrast head CT slices provided above (ordered from inferior to superior). Is there intracranial hemorrhage on this head CT? Provide a clear clinical judgment and briefly describe any supporting findings.”
- Binary score: “You are a board-certified neuroradiologist reviewing the axial non-contrast head CT slices provided above (ordered from inferior to superior). Is there intracranial hemorrhage on this head CT? Reply with strictly one word: Yes or No.” The assistant turn was started with “Answer:”, and the probabilities of ” Yes” and ” No” as the next token were read.

*NeuroVFM-LLM.* System message: “You are an expert neuro-radiologist AI assistant. Analyze the provided neuroimaging study and answer the user’s request. /no_think”. The user message contained <image tokens> followed by one of the instructions below.

- Free-text report (the model’s native format): “Generate a concise report of the key positive findings for this study. Format your response as JSON with the following keys: ‘exam_type’ and ‘findings’.”
- Direct question (assistant turn started with an empty thinking block, “<think> </think>”): “Is there intracranial hemorrhage on this head CT? Provide a clear clinical judgment and briefly describe any supporting findings.”
- Binary score (assistant turn started with an empty thinking block followed by “Answer:”): “Is there intracranial hemorrhage on this head CT? Reply with strictly one word: Yes or No.”

*Classification of free-text reports (Qwen4-35B-A3B-FP8, vLLM, temperature 0, thinking disabled, output constrained to JSON).* System message:

```
You are a neuroradiologist annotating machine-generated head CT reports.
Decide whether the report states that the patient has INTRACRANIAL
HEMORRHAGE on this examination.
Classify the whole report into exactly one category:

"positive" - the report states intracranial hemorrhage as a current
finding, definitely or as the favored interpretation.
  Includes: hemorrhage, hematoma (subdural, epidural,
intraparenchymal/intracerebral), subarachnoid or intraventricular
hemorrhage,
  bleed/bleeding, hemorrhagic transformation or hemorrhagic contusion;
acute, subacute, or chronic; any location or size.
  Includes wording such as "consistent with", "compatible with",
"representing", "likely", "probable", "suggestive of", "concerning for".
  "No other intracranial hemorrhage" after a hemorrhage was described still
```

counts as positive.

"uncertain" - intracranial hemorrhage is raised only as a possibility, not as the favored interpretation:
  "possible", "may/might/could represent", "cannot exclude", "questionable", "equivocal", "suspicious for",
  or hemorrhage listed as one item of a differential ("hemorrhage or calcification", "mass or hemorrhage").

"explicit_negative" - the report states that there is no intracranial hemorrhage (negation covers every item in a coordinated list,
  e.g. "no evidence of midline shift or extra-axial hemorrhage" negates hemorrhage), and no hemorrhage is reported elsewhere.

"not_mentioned" - the report neither reports nor denies intracranial hemorrhage. Use this also when the only related content is:
  - image descriptions without a hemorrhage term (hyperdense/high-attenuation lesion, subdural or extra-axial fluid collection, hygroma, contusion without "hemorrhagic"),
  - extracranial bleeding (scalp, subgaleal, periorbital, facial, soft-tissue hematoma; blood in paranasal sinuses),
  - hemorrhage mentioned only as past history or clinical indication, not as a finding on this scan.

Return JSON: {"category": ..., "evidence": "<the shortest verbatim quote that decides the category, or empty>"}

The user message was “Report:” followed by the report text. The dataset, model, and reference standard were not shown.

## Appendix S2: Data Selection, Preprocessing, and Inference Details

*CQ500.* One axial, non-contrast, soft-tissue-kernel head series was selected per examination by fixed rules: contrast-enhanced, bone-kernel, and nonaxial series were excluded, and in 13 examinations that also contained trauma CT of the body, a series with a craniocaudal extent of 110–220 mm was preferred. One examination with only four sections was excluded.

*RSNA.* Of the 21 744 examinations in the labeled portion of the dataset, 997 with irregular series were excluded (gaps or duplicated section positions, more than one orientation, or a craniocaudal extent outside 100–250 mm). One examination per patient was kept (18 120 examinations; prevalence of hemorrhage, 40.1%), and 500 examinations were drawn by simple random sampling with a fixed random seed; the single labeled axial series of each examination was used. RSNA does not provide labels for chronic hemorrhage, mass effect, or midline shift.

*Preprocessing and inference.* For NeuroVFM-LLM, the volume was resampled to $1 \times 1 \times 4$ mm and divided into three-dimensional patches in three windows (brain, blood, and bone). For MedGemma 2, axial sections ordered from inferior to superior were uniformly sampled to at most 32 and input as color images with the three official windows. MedGemma 2 26B is a mixture-of-experts model with 25.2 billion parameters, of which 3.8 billion are active during inference. Inference used bfloat16 precision.

## Table S1: Agreement among the Free-Text Categories and Two Radiologists

| Model | Reports | Automated vs Reader 1 | Automated vs Reader 2 | Reader 1 vs Reader 2 |
| --- | --- | --- | --- | --- |
| NeuroVFM-LLM | 50 | 50/50; 50/50 | 50/50; 50/50 | 50/50; 50/50 |
| MedGemma 2 26B | 50 | 49/50; 48/50 | 50/50; 49/50 | 49/50; 49/50 |
| MedGemma 2 E4B | 50 | 50/50; 50/50 | 50/50; 50/50 | 50/50; 50/50 |
| MedGemma 2 26B, thinking mode | 50 | 48/50; 48/50 | 48/50; 48/50 | 50/50; 50/50 |
| MedGemma 2 E4B, thinking mode | 50 | 49/50; 48/50 | 49/50; 49/50 | 50/50; 49/50 |
| Total, reported or not | 250 | 246/250 (98.4); $\kappa = 0.97$ [0.94, 0.99] | 247/250 (98.8); $\kappa = 0.98$ [0.94, 1.00] | 249/250 (99.6); $\kappa = 0.99$ [0.98, 1.00] |
| Total, four categories | 250 | 244/250 (97.6); $\kappa = 0.96$ [0.93, 0.99] | 246/250 (98.4); $\kappa = 0.97$ [0.95, 0.99] | 248/250 (99.2); $\kappa = 0.99$ [0.97, 1.00] |

Note.—For each model, values are agreement on whether hemorrhage was reported; agreement in the four categories. Reports classified as positive or uncertain were considered to have reported hemorrhage. Data in parentheses are percentages; data in brackets are 95% CIs for $\kappa$, obtained by bootstrap resampling of the 250 reports (5000 resamples). For each model and output, 25 reports classified as reported and 25 as not reported were randomly selected from both datasets. Reader 1 was a radiology fellow (postgraduate year 6) and reader 2 a radiology resident (postgraduate year 5); both were blinded to the model, dataset, reference standard, automated categories, and each other’s classifications. Three reports described a contusion or a hyperdense area and stated that there was no intracranial hemorrhage; both readers classified them as denials, whereas the automated categories classified them as reported. The only report on which the readers disagreed on whether hemorrhage was reported described a postoperative “subdural collection” followed by “no evidence of acute intracranial hemorrhage” (reader 1, positive; reader 2 and automated, denial).

## Table S2: Classification of Free-Text Reports

| Dataset and Model | Hemorrhage: Positive / Uncertain / Denial / Not Mentioned | No Hemorrhage: Positive / Uncertain / Denial / Not Mentioned |
| --- | --- | --- |
| ***CQ500*** | | |
| NeuroVFM-LLM | 126 / 1 / 0 / 78 | 6 / 0 / 0 / 279 |
| MedGemma 2 26B | 95 / 0 / 110 / 0 | 19 / 0 / 266 / 0 |
| MedGemma 2 E4B | 8 / 1 / 193 / 3 | 1 / 0 / 282 / 2 |
| ***RSNA*** | | |
| NeuroVFM-LLM | 133 / 0 / 0 / 67 | 4 / 1 / 0 / 295 |
| MedGemma 2 26B | 108 / 2 / 90 / 0 | 32 / 1 / 266 / 1 |
| MedGemma 2 E4B | 28 / 4 / 165 / 3 | 4 / 0 / 295 / 1 |

Note.—Free-text reports without the thinking mode. Reports classified as positive or uncertain were considered to have reported hemorrhage.

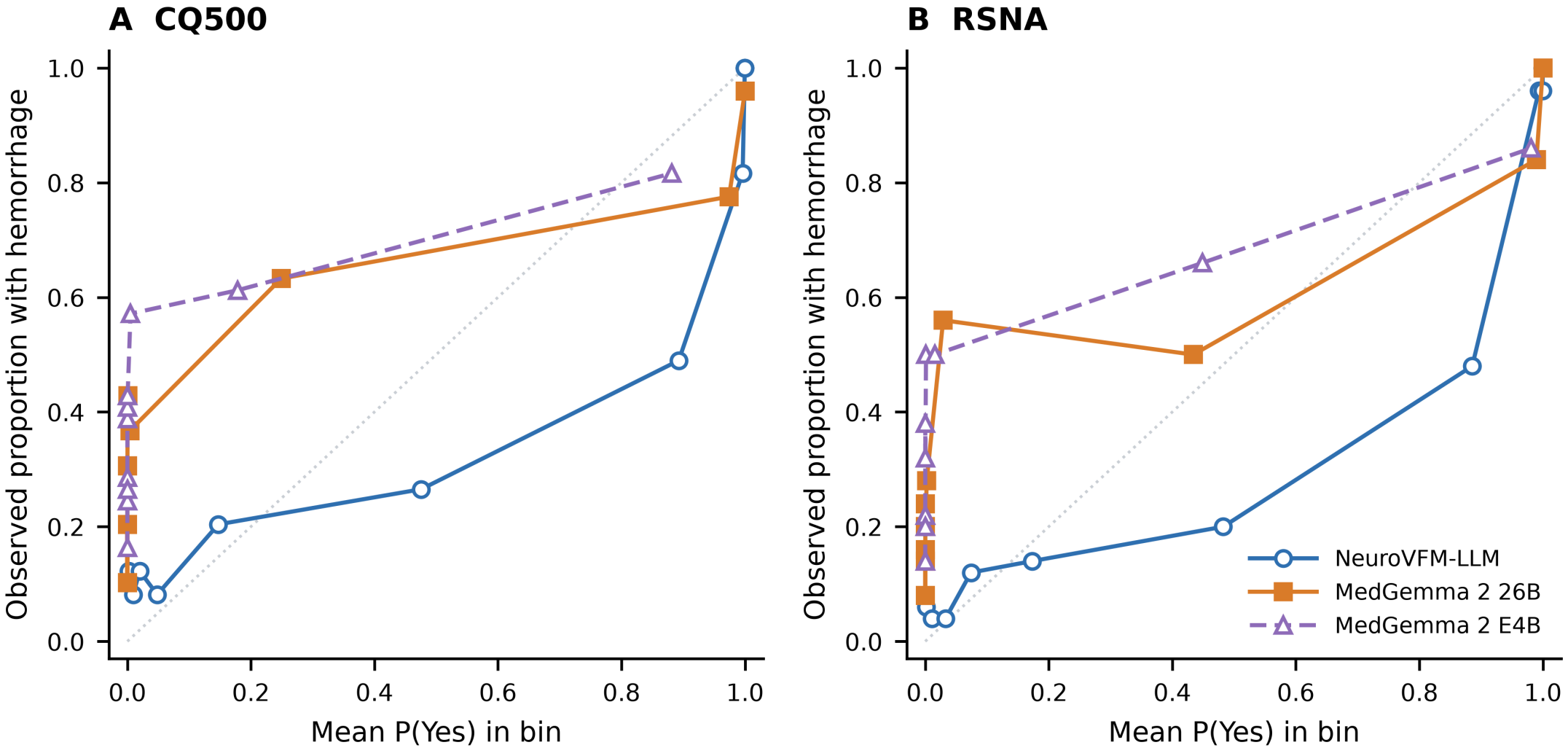

**Figure S1.** Reliability diagrams of the binary score in CQ500 (A; n = 490) and RSNA (B; n = 500), with 10 bins of equal size. The dotted line shows perfect calibration. In CQ500, calibration intercept and slope were −0.85 (95% CI: −1.52, −0.24) and 0.40 (95% CI: 0.35, 0.47) for NeuroVFM-LLM, 6.79 (95% CI: 6.17, 7.34) and 0.19 (95% CI: 0.15, 0.23) for MedGemma 2 26B, and 8.27 (95% CI: 7.81, 8.65) and 0.18 (95% CI: 0.14, 0.23) for MedGemma 2 E4B; Brier scores were 0.142, 0.246, and 0.335. In RSNA, they were −1.27 (95% CI: −1.79, −0.76) and 0.54 (95% CI: 0.46, 0.64), 4.84 (95% CI: 4.09, 5.48) and 0.22 (95% CI: 0.19, 0.27), and 7.23 (95% CI: 6.70, 7.67) and 0.19 (95% CI: 0.15, 0.24); Brier scores were 0.111, 0.210, and 0.293.

# Table S3: Paired Comparison of Outputs in the Same Examinations

| Model and Comparison (A vs B) | Hemorrhage: Negative Only with A / Only with B | McNemar P (Sensitivity) | No Hemorrhage: False-Positive Results Added / Removed | Difference in F1 (B − A) [95% CI] | P |
|---|---|---|---|---|---|
| ***CQ500 (n = 490)*** | | | | | |
| **NeuroVFM-LLM** | | | | | |
| Free text vs direct answer | 25 / 16 | .21 | 22 / 3 | −0.008 [−0.059, 0.042] | .76 |
| Free text vs score, default | 42 / 0 | < .001 | 43 / 0 | 0.048 [0.003, 0.094] | .04 |
| Free text vs score, specificity 95% | 22 / 3 | < .001 | 12 / 4 | 0.049 [0.011, 0.088] | .009 |
| Free text vs score, specificity 90% | 29 / 3 | < .001 | 24 / 2 | 0.041 [0.001, 0.082] | .047 |
| Free text vs score, specificity 80% | 44 / 0 | < .001 | 50 / 0 | 0.040 [−0.006, 0.087] | .10 |
| Direct answer vs score, default | 37 / 4 | < .001 | 35 / 11 | 0.056 [0.009, 0.103] | .02 |
| Direct answer vs score, specificity 95% | 23 / 13 | .13 | 7 / 18 | 0.057 [0.011, 0.102] | .02 |
| Direct answer vs score, specificity 80% | 38 / 3 | < .001 | 42 / 11 | 0.048 [0.001, 0.097] | .04 |
| **MedGemma 2 26B** | | | | | |
| Free text vs direct answer | 10 / 21 | .07 | 5 / 14 | −0.034 [−0.088, 0.015] | .19 |
| Direct answer vs score, default | 8 / 0 | .008 | 7 / 0 | 0.024 [−0.002, 0.054] | .07 |
| Free text vs score, specificity 90% | 25 / 6 | < .001 | 16 / 8 | 0.063 [0.015, 0.110] | .007 |
| Free text vs score, specificity 80% | 39 / 4 | < .001 | 38 / 4 | 0.074 [0.022, 0.125] | .003 |
| Direct answer vs score, specificity 90% | 30 / 0 | < .001 | 17 / 0 | 0.097 [0.053, 0.144] | < .001 |
| Direct answer vs score, specificity 80% | 46 / 0 | < .001 | 43 / 0 | 0.108 [0.054, 0.163] | .001 |
| **MedGemma 2 E4B** | | | | | |
| Free text vs direct answer | 24 / 3 | < .001 | 4 / 0 | 0.166 [0.094, 0.243] | < .001 |
| Direct answer vs score, default | 15 / 2 | .002 | 6 / 1 | 0.083 [0.031, 0.136] | .001 |
| Free text vs score, specificity 90% | 61 / 0 | < .001 | 27 / 0 | 0.378 [0.309, 0.452] | < .001 |

| Model and Comparison (A vs B) | Hemorrhage: Negative Only with A / Only with B | McNemar P (Sensitivity) | No Hemorrhage: False-Positive Results Added / Removed | Difference in F1 (B − A) [95% CI] | P |
| --- | --- | --- | --- | --- | --- |
| Free text vs score, specificity 80% | 91 / 0 | < .001 | 54 / 0 | 0.472 [0.406, 0.546] | < .001 |
| Direct answer vs score, specificity 90% | 42 / 2 | < .001 | 23 / 0 | 0.212 [0.141, 0.283] | < .001 |
| Direct answer vs score, specificity 80% | 70 / 0 | < .001 | 50 / 0 | 0.306 [0.236, 0.382] | < .001 |
| ***RSNA (n = 500)*** | | | | | |
| **NeuroVFM-LLM** | | | | | |
| Free text vs direct answer | 33 / 9 | < .001 | 33 / 3 | 0.014 [−0.030, 0.064] | .56 |
| Free text vs score, default | 44 / 2 | < .001 | 42 / 1 | 0.044 [−0.001, 0.094] | .053 |
| Free text vs score, specificity 95% | 32 / 2 | < .001 | 10 / 1 | 0.078 [0.040, 0.118] | < .001 |
| Free text vs score, specificity 90% | 37 / 2 | < .001 | 24 / 1 | 0.062 [0.022, 0.106] | .006 |
| Free text vs score, specificity 80% | 44 / 1 | < .001 | 55 / 1 | 0.022 [−0.022, 0.073] | .35 |
| Direct answer vs score, default | 24 / 6 | .001 | 32 / 21 | 0.030 [−0.010, 0.074] | .14 |
| Direct answer vs score, specificity 95% | 17 / 11 | .34 | 7 / 28 | 0.064 [0.025, 0.103] | < .001 |
| Direct answer vs score, specificity 80% | 25 / 6 | < .001 | 43 / 19 | 0.008 [−0.031, 0.054] | .69 |
| **MedGemma 2 26B** | | | | | |
| Free text vs direct answer | 5 / 28 | < .001 | 2 / 28 | −0.050 [−0.103, 0.003] | .06 |
| Direct answer vs score, default | 15 / 0 | < .001 | 11 / 0 | 0.046 [0.011, 0.083] | .006 |
| Free text vs score, specificity 90% | 19 / 15 | .61 | 14 / 16 | 0.019 [−0.029, 0.068] | .44 |
| Free text vs score, specificity 80% | 37 / 2 | < .001 | 29 / 6 | 0.082 [0.037, 0.133] | < .001 |
| Direct answer vs score, specificity 90% | 27 / 0 | < .001 | 24 / 0 | 0.069 [0.023, 0.118] | .002 |
| Direct answer vs score, specificity 80% | 58 / 0 | < .001 | 49 / 0 | 0.131 [0.073, 0.195] | < .001 |
| **MedGemma 2 E4B** | | | | | |
| Free text vs direct answer | 20 / 12 | .22 | 9 / 2 | 0.048 [−0.030, 0.127] | .23 |

| Model and Comparison (A vs B) | Hemorrhage: Negative Only with A / Only with B | McNemar P (Sensitivity) | No Hemorrhage: False-Positive Results Added / Removed | Difference in F1 (B − A) [95% CI] | P |
| --- | --- | --- | --- | --- | --- |
| Direct answer vs score, default | 21 / 1 | < .001 | 5 / 3 | 0.121 [0.068, 0.178] | < .001 |
| Free text vs score, specificity 90% | 56 / 1 | < .001 | 28 / 0 | 0.274 [0.203, 0.349] | < .001 |
| Free text vs score, specificity 80% | 79 / 0 | < .001 | 56 / 0 | 0.327 [0.255, 0.405] | < .001 |
| Direct answer vs score, specificity 90% | 48 / 1 | < .001 | 23 / 2 | 0.227 [0.162, 0.294] | < .001 |
| Direct answer vs score, specificity 80% | 71 / 0 | < .001 | 49 / 0 | 0.280 [0.210, 0.355] | < .001 |

Note.—“Negative only with A” is the number of hemorrhages negative with A and positive with B (newly detected by B), and “only with B” the reverse.

## Appendix S3: Application of Thresholds to a Population with a Different Prevalence

CQ500 was collected in two batches (B1 and B2 in the dataset), and B2 was selected to include more critical findings. Of the 490 examinations analyzed, B1 contained 213 examinations (35 with hemorrhage; prevalence, 16.4%) and B2 contained 277 (170; prevalence, 61.4%). To examine whether a fixed threshold can be applied to a population with a different prevalence, thresholds for the binary score were set on B2 and applied unchanged to B1. In B1, the AUC of the binary score was 0.953 for NeuroVFM-LLM, 0.878 for MedGemma 2 26B, and 0.731 for MedGemma 2 E4B.

For NeuroVFM-LLM, the threshold targeting 90% specificity in all B2 examinations increased sensitivity in B1 from 68.6% with the free-text report to 80.0%, at a specificity of 96.6%. A threshold targeting 90% specificity among B2 examinations that the free-text report did not call positive recovered four of 11 free-text misses with 4.0 additional false-positive results per 100 examinations without hemorrhage. For MedGemma 2 26B, the first threshold gave an F1 score of 0.677 (free-text report, 0.615), and the second recovered six of 15 misses (3.0 additional false-positive results). Because B1 contained only 35 hemorrhages, these estimates are imprecise.

# Table S4: Thresholds Set on B2 (n = 277) Applied Unchanged to B1 (n = 213)

| Model (Free-Text Misses in B1) | Threshold Target in B2 | Recovered/Missed (%) | Additional False-Positive Results per 100 without Hemorrhage |
| --- | --- | --- | --- |
| NeuroVFM-LLM (11) | Specificity 95% | 3/11 (27.3) | 3.4 (6/175) |
| NeuroVFM-LLM (11) | Specificity 90% | 4/11 (36.4) | 4.0 (7/175) |
| MedGemma 2 26B (15) | Specificity 95% | 3/15 (20.0) | 1.8 (3/168) |
| MedGemma 2 26B (15) | Specificity 90% | 6/15 (40.0) | 3.0 (5/168) |
| MedGemma 2 E4B (32) | Specificity 90% | 11/32 (34.4) | 7.3 (13/177) |

Note.—In B1 (35 with hemorrhage, 178 without), the free-text report had a sensitivity of 68.6% and specificity of 98.3% for NeuroVFM-LLM, 57.1% and 94.4% for MedGemma 2 26B, and a sensitivity of 8.6% for E4B. Thresholds were set in B2 among examinations that the free-text report did not call positive. The denominator for additional false-positive results is examinations without hemorrhage in B1 that the free-text report did not call positive.